\PassOptionsToClass{12pt}{jmlr}
\documentclass{colt2026}
\usepackage{times}
\usepackage{preprint}
\usepackage{microtype}
\usepackage{mathtools}
\DontPrintSemicolon
\LinesNumbered
\newtheorem{ass}{Assumption}
\newtheorem{myRemark}{Remark}
\def\endenv{\hfill\raisebox{1pt}{$\triangleleft$}\smallskip}
\allowdisplaybreaks[2]

\def\x{\mathbf{x}}
\def\y{\mathbf{y}}
\def\z{\mathbf{z}}
\def\v{\mathbf{v}}
\def\a{\mathbf{a}}
\def\h{\mathbf{h}}
\def\p{\mathbf{p}}
\def\q{\mathbf{q}}
\def\w{\mathbf{w}}
\def\R{\mathbb{R}}
\def\X{\mathcal{X}}
\def\C{\mathcal{C}}
\def\Reg{\textnormal{\textsc{Reg}}}
\newcommand{\zero}{\mathbf{0}}
\newcommand{\matI}{\mathbf{I}}
\newcommand{\matA}{\mathbf{A}}
\newcommand{\matS}{\mathbf{S}}
\newcommand{\matB}{\mathbf{B}}
\newcommand{\matH}{\mathbf{H}}
\newcommand{\matQ}{\mathbf{Q}}
\newcommand{\matW}{\mathbf{W}}
\newcommand{\matL}{\mathbf{L}}
\newcommand{\tht}{\boldsymbol{\theta}}
\newcommand{\xivec}{\boldsymbol{\xi}}
\newcommand{\nuvec}{\boldsymbol{\nu}}
\newcommand{\muvec}{\boldsymbol{\mu}}
\DeclarePairedDelimiter\norm{\lVert}{\rVert}

\newcommand{\inner}[2]{\langle #1,#2\rangle}
\DeclareMathOperator{\diag}{diag}
\DeclareMathOperator{\diam}{diam}
\DeclareMathOperator*{\argmin}{argmin}
\newcommand{\grad}{\nabla f_t(\x_t)}
\newcommand{\lin}{\inner{\grad}{\x_t-\x}}
\newcommand{\gradenergy}{\sum_{t=1}^T\norm{\grad}^2}
\newcommand{\sqdir}{\sum_{t=1}^T\lin^2}
\newcommand{\sqdist}{\sum_{t=1}^T\norm{\grad}^2\norm{\x_t-\x}^2}

\title[Revisiting Universal OCO]{Revisiting Universal Online Convex Optimization}
\coltauthor{%
  \Name{Wenhao Yang} \Email{yangwh@lamda.nju.edu.cn}\\
  \addr State Key Laboratory of Novel Software Technology, Nanjing University, Nanjing 210023, China\\
  \addr School of Artificial Intelligence, Nanjing University, Nanjing 210023, China
  \AND
  \Name{Matan Schliserman} \Email{schliserman@mail.tau.ac.il}\\
  \addr Blavatnik School of Computer Science and AI, Tel Aviv University
  \AND
  \Name{Peng Zhao} \Email{zhaop@lamda.nju.edu.cn}\\
  \addr State Key Laboratory of Novel Software Technology, Nanjing University, Nanjing 210023, China\\
  \addr School of Artificial Intelligence, Nanjing University, Nanjing 210023, China
  \AND
  \Name{Tomer Koren} \Email{tkoren@tauex.tau.ac.il}\\
  \addr Blavatnik School of Computer Science and AI, Tel Aviv University\\
  \addr Google Research Tel Aviv
  \AND
  \Name{Lijun Zhang} \Email{zhanglj@lamda.nju.edu.cn}\\
  \addr State Key Laboratory of Novel Software Technology, Nanjing University, Nanjing 210023, China\\
  \addr School of Artificial Intelligence, Nanjing University, Nanjing 210023, China
}
\hypersetup{pdftitle={Revisiting Universal Online Convex Optimization},
  pdfauthor={Wenhao Yang, Matan Schliserman, Peng Zhao, Tomer Koren, Lijun Zhang},pdfsubject={Preprint},
  pdfkeywords={online convex optimization, universal algorithms, parameter-free online learning}}

\begin{document}
\maketitle
\begin{abstract}
Universal online convex optimization aims to attain the optimal regret bounds for multiple types of convex functions simultaneously without knowing the function type. In the literature, nearly all universal algorithms follow a two-layer online ensemble framework, which maintains $O(\log T)$ experts to handle uncertainty about the functions and employs a meta-algorithm to aggregate their decisions. However, it remains unclear whether maintaining multiple experts in such a framework is an unavoidable cost of achieving universality. In this paper, we develop a universal algorithm that uses a single base learner to attain the optimal regret bounds of $O(\sqrt{T})$, $O(d\log T)$, and $O(\log T)$ for general convex, exp-concave, and strongly convex functions, respectively. Our key idea is to introduce a lifted domain that enables joint optimization of the decision and the learning rate. Within this domain, we combine two second-order regularizers through their parallel sum to simultaneously adapt to exp-concavity and strong convexity. The resulting algorithm attains the optimal regret bounds for both function types, but incurs a suboptimal $O(\sqrt{T\log T})$ regret for general convex functions. To improve this bound, we incorporate a Euclidean regularizer and optimize its relative weight jointly with the lifted decision, attaining $O(\sqrt T)$ regret for general convex functions while retaining both logarithmic bounds. Finally, we extend the improved algorithm to a parameter-free version that retains these guarantees without prior knowledge of the horizon, curvature parameters, domain diameter, or gradient bound.
\end{abstract}

\section{Introduction}
\label{sec:intro}

Online convex optimization (OCO) is an extensively studied framework for sequential decision making \citep{shalevshwartz2012,hazan2016}. In each round $t$, the learner selects a decision $\x_t$ from a convex domain $\X\subseteq\R^d$, incurs a loss $f_t(\x_t)$, and observes the gradient $\grad$. The standard performance measure is the \emph{static regret}:
\begin{equation*}
 \Reg_T=\sum_{t=1}^T f_t(\x_t)-\min_{\x\in\X}\sum_{t=1}^T f_t(\x),
\end{equation*}
which compares the cumulative loss of the learner with that of the best fixed decision in hindsight. 

There exist plenty of online algorithms that attain regret bounds of $O(\sqrt T)$ for general convex functions \citep{zinkevich2003}, $O(d\log T)$ for exp-concave functions, and $O(\log T)$ for strongly convex functions \citep{hazan2007}, where the $O(\cdot)$ notation omits the dependence on the domain diameter, gradient bound, and curvature parameters. These bounds are proved to be minimax optimal \citep{ordentlich1998,abernethy2008}. However, most of these algorithms are tailored to a specific function type and require estimates of the corresponding strong convexity or exp-concavity parameter. These limitations motivate the development of universal online learning \citep{vanerven2016,wang2020maler,zhang2022usc}. In the literature, nearly all universal algorithms adopt a two-layer online ensemble framework \citep{bianchi-2006-prediction,JMLR24:Sword++}. Specifically, they maintain $O(\log T)$ experts with different configurations to handle uncertainty about the function type and curvature parameters, and employ a meta-algorithm to track the best expert. The use of multiple experts in this framework naturally raises concerns about computational efficiency, motivating efforts to reduce the cost of universal algorithms. In particular, \citet{yang2024projection} reduce the number of projections onto the feasible domain from $O(\log T)$ to $1$ per round. However, their algorithm still maintains $O(\log T)$ experts in each round. 

Despite advances in universal online learning, most studies still regard maintaining additional experts as n unavoidable cost of achieving universality, while approaches outside the online ensemble framework remain largely unexplored. To the best of our knowledge, only a few studies have explored alternatives, but their guarantees remain limited in either the regret bounds or the function types they cover. Specifically, \citet{cutkosky2018} develop a reduction that adapts a single base learner to unknown strong convexity, attaining a suboptimal $O(\log^2 T)$ regret bound for strongly convex functions while retaining a general convex guarantee with additional logarithmic factors. More recently, \citet{asgari2026} combine a single quadratic leader with an OGD iterate to attain the optimal $O(\sqrt T)$ regret for general convex functions and adapt to strong convexity. However, neither approach establishes logarithmic regret guarantees for exp-concave functions. 

In this paper, we develop a universal algorithm that attains the optimal regret bounds for all three function types using a single base learner, without relying on the online ensemble framework. Our key idea is to introduce a lifted domain that enables joint optimization of the decision and the learning rate. Specifically, the surrogate losses for exp-concave and strongly convex functions depend on the decision $\x$ and learning rate $\eta$ only through the scaled displacement $\eta(\x-\x_t)$. The reparameterization $\v=\eta\x$ makes these losses jointly convex in $(\v,\eta)$, allowing a single learner to compete with all learning rates without maintaining a separate expert for each candidate. To accommodate both types of curvature, we combine the corresponding second-order regularizers through their parallel sum. The resulting regularizer can be controlled by either component alone, allowing the analysis to exploit the curvature of each function type without identifying it in advance. This yields the optimal logarithmic regret bounds for exp-concave and strongly convex functions, but only a suboptimal $O(\sqrt{T\log T})$ guarantee for general convex functions. To improve the latter, we incorporate a Euclidean regularizer and optimize its relative weight jointly with the lifted decision. The same learner then attains $O(\sqrt T)$ regret for general convex functions while retaining both logarithmic bounds. 

Finally, we extend the improved algorithm to a parameter-free version that requires no prior knowledge of the horizon, curvature parameters, domain diameter, or gradient bound. To set the regularizers without these bounds, we estimate the gradient scale from observed gradients and construct a radius estimate using projections onto the domain. We combine rescaling and restarting to control the effect of changes in these estimates, while preserving the accumulated second-order information across restarts. The resulting algorithm retains both logarithmic regret bounds, with the dependence on a uniform gradient bound replaced by the largest gradient norm observed at the learner's decisions. For general convex functions, it guarantees $O(D\sqrt{\sum_{t=1}^T\norm{\nabla f_t(\x_t)}^2})$ regret without any additional logarithmic factor, where $D$ is used only in the analysis.

\section{Preliminaries and related work}
\label{sec:pre}

In this section, we first introduce the preliminaries of OCO and then review universal algorithms and parameter-free online learning.

\subsection{Preliminaries}

\newtheorem{predef}{Definition}
\newtheorem{prelem}{Lemma}
We introduce three typical assumptions of online convex optimization~\citep{hazan2016}.
\begin{ass}[convex functions]\label{ass:convex}
All the online functions $f_t$ are convex and differentiable over $\X$.
\end{ass}
\begin{ass}[bounded domain]\label{ass:domain}
The feasible domain $\X\subseteq\R^d$ is a compact convex set containing the origin $\zero$, and its diameter is bounded by $D>0$, i.e., $\norm{\x-\y}\le D$ holds for any $\x,\y\in\X$.
\end{ass}
\begin{ass}[bounded gradient norms]\label{ass:gradient}
The gradient norms of all online functions over the domain $\X$ are bounded by $G>0$, i.e., $\norm{\nabla f_t(\x)}\le G$ holds for all $\x\in\X$ and $t\in[T]$.
\end{ass}
Throughout the paper, we use $\norm{\cdot}$ for the $\ell_2$-norm and $\log$ for the natural logarithm. For a positive definite matrix $\matH$, we denote by $\norm{\z}_{\matH}^2=\z^\top\matH\z$ the squared norm induced by $\matH$. Owing to Assumption~\ref{ass:domain}, we have $\norm{\x}\le D$ for any $\x\in\X$.

Next, we state the definitions of strong convexity and exp-concavity~\citep{hazan2016}, and introduce an important property of exp-concave functions~\citep[Lemma~3]{hazan2007}.
\begin{predef}[strongly convex functions]\label{def:sc}
A function $f:\X\to\R$ is called $\lambda$-strongly convex if the condition $f(\y)\ge f(\x)+\inner{\nabla f(\x)}{\y-\x}+\frac{\lambda}{2}\norm{\y-\x}^2$ holds for all $\x,\y\in\X$.
\end{predef}
\begin{predef}[exponentially concave functions]
A function $f:\X\to\R$ is called $\alpha$-exp-concave if the function $\exp(-\alpha f(\cdot))$ is concave over the feasible domain $\X$.
\end{predef}
\begin{prelem}
For an $\alpha$-exp-concave function $f_t:\X\to\R$, if the diameter of $\X$ is bounded by $D$ and $\norm{\nabla f_t(\x)}\le G$ holds for all $\x\in\X$, then we have
\begin{equation}
 f_t(\x_t)-f_t(\x)\le\lin-\frac{\sigma}{4}\lin^2
 \label{eq:expineq}
\end{equation}
for all $\x_t,\x\in\X$, where $\sigma=\min\{\alpha,1/(4DG)\}$.
\end{prelem}

\subsection{Universal algorithms}
\label{sec:related}

An early study on universal OCO is due to \citet{bartlett2007}, who attain $O(\sqrt T)$ and $O(\log T)$ regret for general convex and strongly convex functions, respectively. However, their algorithm requires the modulus of strong convexity of each function after the learner submits the decision.

To adapt to unknown exp-concavity, \citet[Eq.~(6)]{vanerven2016} introduce the following surrogate loss parameterized by a learning rate $\eta>0$,
\begin{equation}
 \ell_{t,\eta}^{\mathrm{exp}}(\x)
   =-\eta\lin+\eta^2\lin^2.
 \label{eq:metagrad}
\end{equation}
Specifically, they maintain an expert for each candidate learning rate to minimize~\eqref{eq:metagrad} and employ a meta-algorithm to aggregate the decisions of these experts. The squared inner product in~\eqref{eq:metagrad} allows them to exploit the negative term in~\eqref{eq:expineq} and attain $O(\frac{d}{\alpha}\log T)$ regret for $\alpha$-exp-concave functions.

Although strongly convex functions are also exp-concave under Assumption~\ref{ass:gradient}, a direct application of the above regret bound introduces an additional factor of $d$. To exploit the squared distance in Definition~\ref{def:sc}, \citet[Eq.~(6)]{wang2020maler} replace $\lin^2$ in~\eqref{eq:metagrad} with $G^2\norm{\x_t-\x}^2$. They further maintain an expert for general convex functions and attain the optimal regret bounds for all three function types. To exploit the smoothness of the online functions, \citet[Eq.~(8)]{wang2020smallloss} further replace $G^2$ with $\norm{\grad}^2$ and introduce
\begin{equation}
 \ell_{t,\eta}^{\mathrm{sc}}(\x)
   =-\eta\lin+\eta^2\norm{\grad}^2\norm{\x_t-\x}^2.
 \label{eq:scsurrogate}
\end{equation}

Alternatively, \citet{zhang2022usc} employ existing online algorithms as experts to minimize the original functions and exploit a second-order regret bound of the meta-algorithm \citep{gaillard2014}. \citet{zhang2025second} further extend this strategy to composite functions. The two-layer online ensemble framework has also been adopted to develop universal algorithms for adaptive regret \citep{zhang2021dual}, gradient-variation regret \citep{yan2023,yan2024,zhao2025}, and delayed feedback \citep{qiu2026}.

\subsection{Parameter-free online learning}

Besides the function type and curvature parameters, the domain diameter and the gradient bound may also be unknown to the learner. In the literature, parameter-free algorithms adapt to the norm of the comparator without tuning the learning rate \citep{mcmahan2014,orabona2016,cutkosky2020}. Several studies further remove the requirement of a gradient bound \citep{cutkosky2017,cutkosky2019,mhammedi2020,cutkosky2024}.

For general convex functions, \citet{duchi2011} construct data-dependent regularizers from the outer products of gradients, and \citet{orabona2018} adapt to an unknown gradient scale. For universal OCO, \citet{mhammedi2019} and \citet{vanerven2021} adapt to an unknown gradient bound while maintaining multiple experts.

Another line of research closely related to our work exploits the connection between online learning and Blackwell approachability \citep{abernethy2011}. Specifically, \citet{grandclement2021} and \citet{grandclement2026} introduce an additional coordinate to represent the scale of a decision and lift the original domain to a convex cone. Since the lifted gradient is orthogonal to the lifted decision, the scale of the comparator can be chosen in hindsight. We exploit this property to compete with all learning rates in~\eqref{eq:metagrad} and~\eqref{eq:scsurrogate} simultaneously.

\subsection{Beyond the online ensemble framework}

\citet[Section~6]{cutkosky2018} propose a reduction that enables a single base learner to adapt to unknown strong convexity. Specifically, they add a weighted average of past decisions to the output of the base learner and project the resulting point onto $\X$. Their reduction attains $O(\frac{1}{\lambda}\log^2 T)$ regret for $\lambda$-strongly convex functions and incurs additional logarithmic factors in the regret bound for general convex functions.

In concurrent work that appeared while we were preparing this manuscript, \citet{asgari2026} also introduces a lifted domain. In our notation, both approaches lift $\x$ to $(\v,\eta)=(\eta\x,\eta)$, so that the scaled displacement $\eta(\x-\x_t)=\v-\eta\x_t$ is linear in $(\v,\eta)$. To adapt to strong convexity, Asgari minimizes a quadratic function of $(\v,\eta)$ involving the squared distance $\norm{\v-\eta\x_t}^2$. The algorithm combines the normalized solution with a separate online gradient descent (OGD) iterate to attain $O(\sqrt T)$ regret for general convex functions.

Neither work establishes a logarithmic regret bound for exp-concave functions. For exp-concave functions, the squared inner product in~\eqref{eq:expineq} can vanish even when $\norm{\x_t-\x}^2$ is positive. We exploit the fact that the same change of variables makes \emph{both} surrogate losses~\eqref{eq:metagrad} and~\eqref{eq:scsurrogate} convex in $(\v,\eta)$. We combine the corresponding second-order regularizers through their parallel sum, allowing a single learner to attain $O(\frac{d}{\alpha}\log T)$ regret for $\alpha$-exp-concave functions and $O(\frac{1}{\lambda}\log T)$ regret for $\lambda$-strongly convex functions. We further incorporate a Euclidean regularizer into the same optimization problem to attain $O(\sqrt T)$ regret for general convex functions without a separate OGD iterate.

\section{Main results}
\label{sec:main}

In this section, we first show how a single learner on a lifted domain can attain the optimal regret bounds for both exp-concave and strongly convex functions. We then improve the regret bound for general convex functions from $O(\sqrt{T\log T})$ to $O(\sqrt T)$ while retaining both logarithmic bounds. Finally, we present a parameter-free extension that requires no prior knowledge of the gradient bound $G$ or the domain diameter $D$.

\subsection{Learning on a lifted domain}
\label{sec:lift}

To see why existing algorithms maintain multiple experts, consider the surrogate loss in~\eqref{eq:metagrad}. When converting the surrogate regret to the linearized regret, we divide by $\eta$. For $\alpha$-exp-concave functions, the resulting quadratic term $\eta\lin^2$ can be offset by the negative term in~\eqref{eq:expineq} if $\eta\le\sigma/4$. However, choosing $\eta$ too small enlarges the contribution of the surrogate regret due to the factor $1/\eta$. A suitable choice of $\eta$ thus depends on the unknown $\alpha$. Similarly, for $\lambda$-strongly convex functions, the choice of $\eta$ in~\eqref{eq:scsurrogate} depends on $\lambda$. We thus ask whether a single learner can compete with all learning rates simultaneously.

Our idea is to optimize $\x$ and $\eta$ jointly. Although the two surrogate losses are generally nonconvex in $(\x,\eta)$, both depend on them only through $\eta(\x-\x_t)$. We thus introduce $\v=\eta\x$ and learn over the \emph{lifted domain}
\[
 \C_\infty=\{(\v,\eta)\in\R^d\times\R:\eta\ge0,\ \v\in\eta\X\},
\]
which is the closed convex cone generated by $\X\times\{1\}$~\citep{boyd2004}.

In each round $t$, we maintain a lifted decision $\z_t=(\v_t,\eta_t)\in\C_\infty$ and submit
\begin{equation}
 \x_t=\begin{cases}
 \v_t/\eta_t,&\eta_t>0,\\
 \zero,&\eta_t=0.
 \end{cases}
 \label{eq:prediction}
\end{equation}
After observing $\grad$, we define
\begin{equation}
 \matB_t=(\matI_d,-\x_t),\qquad \a_t=\matB_t^\top\grad.
 \label{eq:features}
\end{equation}
Since $\matB_t\z=\v-\eta\x_t$ for $\z=(\v,\eta)$, the two surrogate losses become convex quadratic functions of $\z$,
\[
 \a_t^\top\z+(\a_t^\top\z)^2\qquad\text{and}\qquad
 \a_t^\top\z+\norm{\grad}^2\norm{\matB_t\z}^2,
\]
respectively. Moreover, for any $\x\in\X$ and $\eta\ge0$, we have
\begin{equation}
 \matB_t\z_t=\zero,\qquad
 -\a_t^\top(\eta\x,\eta)=\eta\lin.
 \label{eq:identity}
\end{equation}
Thus, the regret on the lifted linear losses against $(\eta\x,\eta)$ equals $\eta$ times the linearized regret against $\x$. A single learner can therefore compete with all learning rates, and we only need to choose $\eta$ in the analysis.

It remains to exploit both quadratic terms in a single update. Let $k=d+1$ and define
\begin{equation}
 \matQ=\diag(\matI_d,D^2),\qquad \matW=G^2\matQ.
 \label{eq:ridge}
\end{equation}
We accumulate the two quadratic terms in
\begin{equation}
 \matA_t=\matW+\sum_{i=1}^t\a_i\a_i^\top,\qquad
 \matS_t=\matW+\sum_{i=1}^t\norm{\nabla f_i(\x_i)}^2\matB_i^\top\matB_i.
 \label{eq:matrices}
\end{equation}
The two matrices capture the squared inner product in~\eqref{eq:expineq} and the squared distance in Definition~\ref{def:sc}, respectively. Adding them would introduce both terms into the regret bound, although the curvature of the functions may offset only one of them. We thus adopt the parallel sum~\citep{anderson1969} of $k\matA_t$ and $\matS_t$,
\begin{equation}
 \matH_t^{-1}=\frac{1}{k}\matA_t^{-1}+\matS_t^{-1}.
 \label{eq:parallel}
\end{equation}
Since $\matH_t\preceq k\matA_t$ and $\matH_t\preceq\matS_t$, we can use either bound in the analysis. The factor $k$ ensures that the regret bound for strongly convex functions is independent of $d$.

Finally, we apply follow-the-regularized-leader (FTRL)~\citep{mcmahan2017} on $\C_\infty$ with the regularizer induced by $\matH_t$,
\begin{equation}
 \z_{t+1}=\argmin_{\z\in\C_\infty}
 \left\{\sum_{i=1}^t\inner{\a_i}{\z}+\frac12\norm{\z}_{\matH_t}^2\right\}.
 \label{eq:quadratic}
\end{equation}
We summarize the procedure in Algorithm~\ref{alg:quad} and present its regret bounds below.

\begin{algorithm2e}[t]
\caption{Universal algorithm for exp-concave and strongly convex functions}
\label{alg:quad}
\KwIn{Domain $\X$, diameter bound $D$, and gradient bound $G$.}
Set $k=d+1$, form $\matQ,\matW$ by~\eqref{eq:ridge}, and initialize $\z_1=\zero$ and $\matA_0=\matS_0=\matW$\;
\For{$t=1,2,\ldots$}{
 Play $\x_t$ by~\eqref{eq:prediction}, observe $\grad$, and form $\matB_t,\a_t$ by~\eqref{eq:features}\;
 Set $\matA_t=\matA_{t-1}+\a_t\a_t^\top$ and $\matS_t=\matS_{t-1}+\norm{\grad}^2\matB_t^\top\matB_t$\;
 Form $\matH_t$ by~\eqref{eq:parallel} and compute $\z_{t+1}$ by~\eqref{eq:quadratic}\;
}
\end{algorithm2e}

\begin{theorem}\label{thm:quad}
Under Assumptions~\ref{ass:convex}, \ref{ass:domain}, and~\ref{ass:gradient}, for every $T\ge2$ and $\x\in\X$, Algorithm~\ref{alg:quad} satisfies
\begin{equation*}
 \Reg_T(\x)\le
 \begin{cases}
  C d\left(DG+1/\alpha\right)\log T & \text{for $\alpha$-exp-concave functions},\\[2pt]
  C\left(DG+G^2/\lambda\right)\log T & \text{for $\lambda$-strongly convex functions},
 \end{cases}
\end{equation*}
where $C$ is a numerical constant. Moreover, for general convex functions, we have
\begin{equation*}
 \Reg_T(\x)\le3D\sqrt{\Big(2G^2+\gradenergy\Big)\log(1+T)}.
\end{equation*}
\end{theorem}

\begin{myRemark}\normalfont
Theorem~\ref{thm:quad} shows that a single learner matches the regret bounds of \citet{hazan2007} for exp-concave and strongly convex functions without knowing the curvature parameters. However, for general convex functions, Algorithm~\ref{alg:quad} only attains a suboptimal regret bound of $O(\sqrt{T\log T})$.
\endenv
\end{myRemark}

\subsection{Optimal regret bounds with a single learner}
\label{sec:single}

In this subsection, we modify the regularizer in~\eqref{eq:quadratic} to attain $O(\sqrt T)$ regret for general convex functions while retaining both logarithmic regret bounds in Theorem~\ref{thm:quad}. For any $\eta>0$, the analysis of Algorithm~\ref{alg:quad} in Appendix~\ref{app:quadratic} gives
\begin{equation*}
 \sum_{t=1}^T\lin
 \le \frac{\Lambda_T}{2\eta}+\frac{\eta}{2}\norm{(\x,1)}_{\matH_T}^2,
 \qquad
 \Lambda_t=\sum_{i=1}^t\norm{\a_i}_{\matH_{i-1}^{-1}}^2.
\end{equation*}
The stability cost $\Lambda_T$ is $O(\log T)$, whereas $\norm{(\x,1)}_{\matH_T}^2$ can grow linearly with $T$. Optimizing over $\eta$ yields $O(\sqrt{T\log T})$ regret. Replacing $\matH_t$ by the fixed matrix $\matQ$ gives a bound of $O(T/\eta+\eta)$, which reduces to $O(\sqrt T)$ for $\eta=\sqrt T$.

A natural way to combine the two regularizers is to take the parallel sum $(\matQ^{-1}+\matH_t^{-1})^{-1}$ as in~\eqref{eq:parallel}. Although this matrix is bounded above by both $\matQ$ and $\matH_t$, the stability cost increases by $\sum_{t=1}^T\norm{\a_t}_{\matQ^{-1}}^2$. This additional term can grow linearly with $T$, so the analysis of Algorithm~\ref{alg:quad} no longer yields logarithmic regret.

In Section~\ref{sec:lift}, we optimize the learning rate jointly with the decision. We now apply the same idea to the relative weight $c$ of the two regularizers. Specifically, we replace the regularizer in~\eqref{eq:quadratic} by
\begin{equation*}
 \min_{c>0}\left\{\frac12\norm{\z}_{\matL_t(c)^{-1}}^2+\phi_t(c)\right\},
 \qquad \matL_t(c)=\matQ^{-1}+c\matH_t^{-1}.
\end{equation*}
As $c$ tends to zero, the quadratic term approaches $\frac12\norm{\z}_{\matQ}^2$. For large $c$, it is at most $\frac{1}{2c}\norm{\z}_{\matH_t}^2$. Thus, without $\phi_t(c)$, the learner could drive the regularizer to zero for any fixed $\z$ by increasing $c$. We use an entropy term to penalize large weights and add $3c\Lambda_t$ to account for the stability cost of $c\matH_t^{-1}$. With $\tht_t=-\sum_{i=1}^t\a_i$, the joint update is
\begin{equation}
 (\z_{t+1},c_{t+1})=\argmin_{\z\in\C_\infty,\,c>0}\bigg\{-\inner{\tht_t}{\z}+\frac12\norm{\z}_{\matL_t(c)^{-1}}^2+8c\left(\log\frac{8c}{G^2}-1\right)+3c\Lambda_t\bigg\},
 \label{eq:joint}
\end{equation}
where the last two terms constitute $\phi_t(c)$. We prove that~\eqref{eq:joint} is jointly convex and has a unique solution in Appendix~\ref{app:duality} and describe how to compute it in Appendix~\ref{app:solver}.

\begin{algorithm2e}[t]
\caption{Universal algorithm for all three function types}
\label{alg:single}
\KwIn{Domain $\X$, diameter bound $D$, and gradient bound $G$.}
Set $k=d+1$, form $\matQ,\matW$ by~\eqref{eq:ridge}, and initialize $\beta_0=1$, $\Lambda_0=0$, $\tht_0=\zero$, $\z_1=\zero$, $\matA_0=\matS_0=\matW$ and $\matH_0^{-1}=(1+1/k)\matW^{-1}$\;
\For{$t=1,2,\ldots$}{
 Play $\x_t$ by~\eqref{eq:prediction}, observe $\grad$, and form $\matB_t,\a_t$ by~\eqref{eq:features}\;
 Set $\tht_t=\tht_{t-1}-\a_t$ and $\Lambda_t=\Lambda_{t-1}+\norm{\a_t}_{\matH_{t-1}^{-1}}^2$\;
 Add $\a_t\a_t^\top$ and $\norm{\grad}^2\matB_t^\top\matB_t$ to the respective data matrices\;
 Set $\beta_t=\beta_{t-1}$\;
 \Repeat{the norm condition~\eqref{eq:guard} holds}{
  Use $\beta_t\matW$ in place of $\matW$ in~\eqref{eq:matrices} and compute $\matH_t$ by~\eqref{eq:parallel}\;
  Solve~\eqref{eq:joint} and set $\xivec_t=\matL_t(c_{t+1})^{-1}\z_{t+1}$\;
  \If{the norm condition~\eqref{eq:guard} fails}{Set $\beta_t=2\beta_t$\;}
 }
}
\end{algorithm2e}

As shown in Section~\ref{sec:potential}, the optimal weight depends exponentially on the second-order potential. To control the change in this weight, we replace $\matW$ by $\beta_t\matW$ in~\eqref{eq:matrices}, keeping the two sums (the data matrices) unchanged. We start with $\beta_t=\beta_{t-1}$ and double $\beta_t$ until the solution of~\eqref{eq:joint} satisfies
\begin{equation}
 \norm{\matH_t^{-1}\xivec_t}_{\matW}\le1,\qquad
 \xivec_t=\matL_t(c_{t+1})^{-1}\z_{t+1}.
 \label{eq:guard}
\end{equation}
We summarize the procedure in Algorithm~\ref{alg:single} and show in Section~\ref{sec:potential} that $\beta_T=O(\log T)$.

\begin{theorem}\label{thm:single}
Under Assumptions~\ref{ass:convex}, \ref{ass:domain}, and~\ref{ass:gradient}, there exists a numerical constant $C$ such that, for every $T\ge2$ and $\x\in\X$, Algorithm~\ref{alg:single} satisfies
\begin{equation*}
 \Reg_T(\x)\le
 \begin{cases}
  2D\sqrt{G^2+\gradenergy} & \text{for general convex functions},\\[4pt]
  C d\left(DG+1/\alpha\right)\log T & \text{for $\alpha$-exp-concave functions},\\[2pt]
  C\left(DG+G^2/\lambda\right)\log T & \text{for $\lambda$-strongly convex functions}.
 \end{cases}
\end{equation*}
\end{theorem}

\begin{myRemark}\normalfont
Compared with Theorem~\ref{thm:quad}, the regret bound for general convex functions is improved from $O(\sqrt{T\log T})$ to $O(\sqrt T)$, while both logarithmic regret bounds are retained. The three regret bounds match those of \citet{wang2020maler}, but are attained by a single learner instead of $O(\log T)$ experts. Compared with \citet{asgari2026}, Theorem~\ref{thm:single} further covers exp-concave functions, and requires no separate OGD sequence for general convex functions.
\endenv
\end{myRemark}

\subsection{Extension to parameter-free algorithms}
\label{sec:free}

In this subsection, we present a \emph{parameter-free} version of Algorithm~\ref{alg:single} that requires no prior knowledge of the gradient bound $G$ or the domain diameter $D$.

\paragraph{Unknown gradient bound.}
Suppose first that $D$ is known. A natural approach is to replace $G$ by the largest gradient norm observed so far,
\begin{equation}
 M_t=\max_{1\le i\le t}\norm{\nabla f_i(\x_i)}.
 \label{eq:maximum}
\end{equation}
Two difficulties then arise. First, the lifted decision $\z_t$ is computed from $M_{t-1}$, whereas $\norm{\grad}$ can be arbitrarily larger, and the norm condition~\eqref{eq:guard} no longer ensures stability in round $t$. To address this difficulty, we multiply $\a_t$ by $\gamma_t=M_{t-1}/M_t$ in the linear term and the stability cost, which ensures $\gamma_t\norm{\grad}\le M_{t-1}$. The additional regret in round $t$ is $(1-\gamma_t)\lin\le D(M_t-M_{t-1})$, and the total cost of rescaling is thus at most $DM_T$, however often the maximum changes.

Second, the constant $G^2$ in the entropy term of~\eqref{eq:joint} has to be replaced by the square of a fixed reference scale $m$, and the resulting regret bounds contain $\log(M_T/m)$. If $m$ is the norm of the first nonzero gradient, the ratio $M_T/m$ can be arbitrarily large. We therefore restart the update with $m=M_t$ whenever $M_t>tM_\tau$, where $\tau$ is the most recent restart round. At each restart, the linear term and the stability cost are reset to zero, while both data matrices are retained. The threshold $tM_\tau$ balances two requirements. On the one hand, it ensures $M_t/m\le t$ between restarts, and the logarithmic term is $O(\log T)$. On the other hand, it is large enough that the regret before the last two restarts is $O(DM_T)$, and hence the regret does not increase with the number of restarts. \citet{mhammedi2019} also employ rescaling and restarting for an unknown gradient bound, but with multiple experts.

\paragraph{Unknown domain diameter.}
In the following, $D=\diam(\X)$ denotes the diameter of $\X$, which is used only in the analysis. To set the regularizer, we need an estimate $R_t$ of the radius. The choice $R_t=\max_{i\le t}\norm{\x_i}$ covers the decisions of the learner, but the norm of the comparator $\x$ may be much larger. In this case, $M_tR_t$ is not an upper bound of $\lin$, and the cost of rescaling cannot be controlled. To resolve this issue, we also include in $R_t$ an approximate minimizer of the current linearized loss over $\X$. Specifically, if $\grad\neq\zero$, we compute
\begin{equation}
 \p_t=\Pi_{\X}\left(-\frac{t^2\rho}{M_t}\grad\right),
 \label{eq:search}
\end{equation}
where $\Pi_\X$ denotes the Euclidean projection onto $\X$, and the trial radius $\rho>0$ is doubled until $\norm{\p_t}\le\rho$. Otherwise, we set $\p_t=\zero$. Since $\norm{\p_t}\le D$, the total number of doublings is at most $\lceil\log_2\max\{1,D/\rho_0\}\rceil$, where $\rho_0$ is the initial value of $\rho$. We then define
\begin{equation}
 R_t=\max\{R_{t-1},\norm{\x_t},\norm{\p_t}\},\qquad K_t=M_t R_t,
 \label{eq:records}
\end{equation}
where $R_t\le D$. In Appendix~\ref{app:discard}, we prove that $\lin\le2K_t+DM_t/t^2$ for every $\x\in\X$. Therefore, $K_t$ takes the place of $M_t$ in the rescaling and restarting rules, i.e., $\gamma_t=K_{t-1}/K_t$, and a restart occurs whenever $K_t>tK_\tau$.

With the estimates $M_t$ and $R_t$, the matrices in~\eqref{eq:ridge} are replaced by
\begin{equation}
 \matQ_t=\diag(\matI_d,R_t^2),\qquad
 \matW_t=M_t^2\matQ_t=\diag(M_t^2\matI_d,K_t^2),
 \label{eq:movingridge}
\end{equation}
and the linear term and the stability cost are updated by
\begin{equation}
 \tht_t=\tht_{t-1}-\gamma_t\a_t,\qquad
 \Lambda_t=\Lambda_{t-1}+\gamma_t^2\norm{\a_t}_{\matH_{t-1}^{-1}}^2 .
 \label{eq:weighted}
\end{equation}
The detailed procedure is summarized in Algorithm~\ref{alg:free}. The first round with $K_t>0$ and every later round with $K_t>tK_\tau$ are called \emph{restart rounds}, and the remaining rounds with $K_t>0$ are called \emph{ordinary rounds}.

\begin{algorithm2e}[t]
\caption{Parameter-free universal algorithm}
\label{alg:free}
\KwIn{Domain $\X$.}
Initialize $k=d+1$, $\z_1=\zero$, $M_0=R_0=K_0=\tau=0$, $\beta_0=1$, $\rho=1$, and both data matrices at zero\;
\For{$t=1,2,\ldots$}{
 Play $\x_t$ by~\eqref{eq:prediction}, observe $\grad$, and form $\matB_t,\a_t$ by~\eqref{eq:features}\;
 Update $M_t$ by~\eqref{eq:maximum}, and add $\a_t\a_t^\top$ and $\norm{\grad}^2\matB_t^\top\matB_t$ to the data matrices\;
 Compute $\p_t$ by~\eqref{eq:search}, doubling $\rho$ while $\norm{\p_t}>\rho$, and update $R_t,K_t$ by~\eqref{eq:records}\;
 Set $\beta_t=\beta_{t-1}$ and form $\matQ_t,\matW_t$ by~\eqref{eq:movingridge}\;
 \uIf{$K_t=0$}{Set $\z_{t+1}=\zero$\;}
 \uElseIf{$\tau=0$ or $K_t>tK_\tau$}{
  Set $\tau=t$, $m=M_t$, $\tht_t=\zero$, $\Lambda_t=0$, $\z_{t+1}=\zero$, and form $\matH_t$ with $\beta_t\matW_t$\;
 }
 \Else{
 Set $\gamma_t=K_{t-1}/K_t$ and update $\tht_t,\Lambda_t$ by~\eqref{eq:weighted}\;
 Run the doubling loop of Algorithm~\ref{alg:single} with $\matQ_t,\matW_t,m$ in place of $\matQ,\matW,G$ to obtain $\beta_t,\matH_t,\z_{t+1}$\;
 }
}
\end{algorithm2e}

\begin{theorem}\label{thm:free}
Under Assumptions~\ref{ass:convex} and~\ref{ass:domain} with $D=\diam(\X)$, for every $T\ge2$ and $\x\in\X$, Algorithm~\ref{alg:free} satisfies
\begin{equation*}
 \Reg_T(\x)\le
 \begin{cases}
  11D\sqrt{\gradenergy}&\text{for general convex functions},\\[4pt]
  C d(DM_T+1/\alpha)\log T&\text{for $\alpha$-exp-concave functions},\\[2pt]
  C(DM_T+M_T^2/\lambda)\log T&\text{for $\lambda$-strongly convex functions},
 \end{cases}
\end{equation*}
where $C$ is a numerical constant and $M_T$ is the largest observed gradient norm.
\end{theorem}

\begin{myRemark}\normalfont
Theorem~\ref{thm:free} retains the regret bounds of Theorem~\ref{thm:single} up to constant factors without knowing $D$ or $G$. Moreover, the gradient bound $G$ is replaced by the largest gradient norm observed at the decisions of the learner.
\endenv
\end{myRemark}

\section{Analysis}
\label{sec:analysis}

In this section, we prove Theorems~\ref{thm:quad} and~\ref{thm:single}. The proof of Theorem~\ref{thm:free} is provided in Appendix~\ref{app:free}.

\subsection{Proof of Theorem~\ref{thm:quad}}
\label{sec:proofquad}

The proof relies on the following two lemmas, which are proved in Appendices~\ref{app:metric} and~\ref{app:quadratic}, respectively.

\begin{lemma}\label{lem:parallel}
For every $\w\in\R^k$, the matrix $\matH_t$ in~\eqref{eq:parallel} satisfies
\begin{equation*}
 \norm{\w}_{\matH_t}^2
  =\min_{\p+\q=\w}\left\{k\norm{\p}_{\matA_t}^2+\norm{\q}_{\matS_t}^2\right\}.
\end{equation*}
Consequently, $\matH_t\preceq k\matA_t$, $\matH_t\preceq\matS_t$, and $\matH_t-\matH_{t-1}\succeq\a_t\a_t^\top/2$. In addition, $\matH_t\succeq\matW/2$ holds for Algorithm~\ref{alg:quad}, and $\matH_t\succeq\beta_t\matW/2$ holds for Algorithm~\ref{alg:single}.
\end{lemma}

\begin{lemma}\label{lem:quadregret}
Under Assumptions~\ref{ass:convex}, \ref{ass:domain}, and~\ref{ass:gradient}, for every $\x\in\X$ and $\eta>0$, Algorithm~\ref{alg:quad} satisfies
\begin{equation*}
 \sum_{t=1}^T\lin
 \le \frac{9\log(1+T)}{2\eta}
    +\frac{\eta}{2}\norm{(\x,1)}_{\matH_T}^2.
\end{equation*}
\end{lemma}

By Assumption~\ref{ass:domain}, $\norm{(\x,1)}_{\matW}^2\le2D^2G^2$ for every $\x\in\X$. For exp-concave functions, we apply Lemma~\ref{lem:quadregret} with $\eta=\sigma/(2k)$ and $\matH_T\preceq k\matA_T$ to obtain
\begin{align*}
 \Reg_T(\x)
 &\overset{\eqref{eq:expineq}}{\le}\sum_{t=1}^T\lin-\frac{\sigma}{4}\sqdir\\
 &\le\frac{9k\log(1+T)}{\sigma}+\frac{\sigma}{2}D^2G^2
 \le9k\max\{4DG,1/\alpha\}\log(1+T)+\frac{DG}{8}.
\end{align*}
For strongly convex functions, we use $\eta=\min\{1/(DG),\lambda/G^2\}$ and $\matH_T\preceq\matS_T$. Since $\eta\norm{\grad}^2\le\lambda$, we have
\begin{align*}
 \Reg_T(\x)
 &\overset{\text{Def.~\ref{def:sc}}}{\le}\sum_{t=1}^T\lin-\frac{\lambda}{2}\sum_{t=1}^T\norm{\x_t-\x}^2\\
 &\le\frac{9\log(1+T)}{2\eta}+\eta D^2G^2+\frac12\sum_{t=1}^T\left(\eta\norm{\grad}^2-\lambda\right)\norm{\x_t-\x}^2\\
 &\le\frac92\max\{DG,G^2/\lambda\}\log(1+T)+DG.
\end{align*}
For general convex functions, $\matH_T\preceq\matS_T$ and $\norm{\x_t-\x}\le D$ imply
\begin{equation*}
 \Reg_T(\x)\le\sum_{t=1}^T\lin
 \le\frac{9\log(1+T)}{2\eta}+\frac{\eta D^2}{2}\Big(2G^2+\gradenergy\Big).
\end{equation*}
The last bound of Theorem~\ref{thm:quad} is obtained by minimizing the right-hand side over $\eta>0$. \hfill\jmlrBlackBox

\subsection{Proof of Theorem~\ref{thm:single}}
\label{sec:potential}
The two regularizers of Algorithm~\ref{alg:single} are analyzed by a common potential. Let $\C_\infty^\circ=\{\nuvec:\inner{\nuvec}{\z}\le0\text{ for all }\z\in\C_\infty\}$ be the polar cone, and define
\begin{align}
 F_t(\xivec)&=\frac12\norm{\xivec}_{\matH_t^{-1}}^2,\qquad
 E_t(\xivec)=G^2\exp\left(\frac{F_t(\xivec)-3\Lambda_t}{8}\right),\notag\\
 \Psi_t(\xivec)&=\frac12\norm{\xivec}_{\matQ^{-1}}^2+E_t(\xivec).
 \label{eq:potential}
\end{align}
The exponential term is the convex conjugate of $\phi_t$ in~\eqref{eq:joint} evaluated at $F_t(\xivec)$, i.e.,
\begin{equation*}
 E_t(\xivec)=\max_{c>0}\left\{cF_t(\xivec)-8c\left(\log\frac{8c}{G^2}-1\right)-3c\Lambda_t\right\}.
\end{equation*}
The term $3\Lambda_t$ offsets the cumulative stability cost in the proof of Lemma~\ref{lem:onestep}. In Appendix~\ref{app:duality}, we prove that the solution of~\eqref{eq:joint} satisfies
\begin{align}
 \nuvec_t&=\argmin_{\nuvec\in\C_\infty^\circ}\Psi_t(\tht_t-\nuvec),
 &\xivec_t&=\tht_t-\nuvec_t,\label{eq:polar}\\
 c_{t+1}&=E_t(\xivec_t)/8,
 &\z_{t+1}&=\nabla\Psi_t(\xivec_t).
 \label{eq:leader}
\end{align}
Let $P_t=\Psi_t(\xivec_t)$. By Lemma~\ref{lem:parallel} and $E_t(\xivec_t)\le P_t$, we have
\begin{equation}
 \frac{\beta_t}{4}\norm{\matH_t^{-1}\xivec_t}_{\matW}^2
 \le F_t(\xivec_t)\le3\Lambda_t+8\log(P_t/G^2).
 \label{eq:betacheck}
\end{equation}
Thus, a linear bound on $P_T$ gives a logarithmic bound on $F_T(\xivec_T)$ whenever $\Lambda_T=O(\log T)$.

\begin{lemma}\label{lem:onestep}
In every round of Algorithm~\ref{alg:single}, each trial of the multiplier satisfies $P_t\le P_{t-1}+\norm{\grad}^2$. Consequently, the doubling procedure terminates, and $P_T\le G^2+\gradenergy$.
\end{lemma}

We first consider general convex functions. Since $\nuvec_T\in\C_\infty^\circ$, we have
\begin{align*}
 \Reg_T(\x)\le\sum_{t=1}^T\lin
 &\overset{\eqref{eq:identity}}{=}\inner{\tht_T}{(\x,1)}
 \overset{\eqref{eq:polar}}{\le}\inner{\xivec_T}{(\x,1)}\\
 &\overset{\eqref{eq:potential}}{\le}2D\sqrt{P_T}
 \le2D\sqrt{G^2+\gradenergy},
\end{align*}
where the last inequality follows from Lemma~\ref{lem:onestep}.

For exp-concave and strongly convex functions, Appendix~\ref{app:metric} proves $\Lambda_T\le9\log(1+T)$. Together with~\eqref{eq:betacheck} and $P_T\le G^2(1+T)$, this bound on $\Lambda_T$ implies $F_T(\xivec_T)\le35\log(1+T)$ for every trial. Moreover, by~\eqref{eq:betacheck}, the norm condition fails only if $\beta_t<4F_t(\xivec_t)$, and hence $\beta_T\le280\log(1+T)$. Since $\inner{\xivec_T}{\eta(\x,1)}\le F_T(\xivec_T)+\frac{\eta^2}{2}\norm{(\x,1)}_{\matH_T}^2$ for every $\eta>0$, we obtain
\begin{align}
 \sum_{t=1}^T\lin
 &\le\frac{35\log(1+T)}{\eta}
       +\frac{\eta}{2}\norm{(\x,1)}_{\matH_T}^2,\notag\\
 \norm{(\x,1)}_{\matH_T}^2
 &\le\min\left\{
 \begin{aligned}
 & k\left(2\beta_TD^2G^2+\sqdir\right),\\
 & 2\beta_TD^2G^2+\sqdist
 \end{aligned}\right\},
 \label{eq:twoquadratics}
\end{align}
where the second bound follows from Lemma~\ref{lem:parallel}. The remaining proof is the same as that of Theorem~\ref{thm:quad}, where we use the first term in~\eqref{eq:twoquadratics} with $\eta=\sigma/(2k)$ for exp-concave functions, and the second term with $\eta=\min\{1/(DG),\lambda/G^2\}$ for strongly convex functions. In either case, the term involving $\beta_T$ is at most $\beta_T DG$, which completes the proof. \hfill\jmlrBlackBox

\subsection{Proof of Lemma~\ref{lem:onestep}}
Let $\xivec=\xivec_{t-1}$, $\y=\matH_{t-1}^{-1}\xivec$, $s=\inner{\a_t}{\y}$ and $\delta=\norm{\a_t}_{\matH_{t-1}^{-1}}^2$. Since $\xivec_0=\zero$ and $\norm{\a_t}_{\matW^{-1}}\le\sqrt2$, the norm condition~\eqref{eq:guard} implies $|s|\le\sqrt2$ in every round. By the representation of $F_t$ as a maximum over $\w$ and Lemma~\ref{lem:parallel}, we have
\begin{align*}
 F_t(\xivec-\a_t)-F_{t-1}(\xivec)
 &\le \max_{\w\in\R^k}\left\{-\frac12\norm{\w-\y}_{\matH_{t-1}}^2
        -\a_t^\top\w-\frac14(\a_t^\top\w)^2\right\}\\
 &\le -s-\frac{s^2}{4}+\frac12(1+s/2)^2\delta
 \le -s-\frac{s^2}{4}+3\delta ,
\end{align*}
where the second inequality bounds the concave function $-u-u^2/4$ at $u=\a_t^\top\w$ by its tangent at $s$ and completes the square in $\w-\y$, and the last inequality uses $|s|\le\sqrt2$. Since $\Lambda_t-\Lambda_{t-1}=\delta$ and $\exp(-u-2u^2)\le1-u$ for $|u|\le1/2$, it holds that
\begin{equation}
 E_t(\xivec-\a_t)
 \le E_{t-1}(\xivec)\exp(-s/8-s^2/32)
 \le E_{t-1}(\xivec)(1-s/8).
 \label{eq:exponential}
\end{equation}
Since $\nuvec_{t-1}$ is feasible in~\eqref{eq:polar} and $\nabla\Psi_{t-1}(\xivec)=\matQ^{-1}\xivec+E_{t-1}(\xivec)\y/8=\z_t$, we obtain
\begin{align*}
 P_t\le\Psi_t(\xivec-\a_t)
 &\overset{\eqref{eq:exponential}}{\le} P_{t-1}
 -\inner{\a_t}{\z_t}
 +\frac12\norm{\a_t}_{\matQ^{-1}}^2\\
 &\overset{\eqref{eq:identity}}{=}P_{t-1}+\frac12\norm{\a_t}_{\matQ^{-1}}^2
 \le P_{t-1}+\norm{\grad}^2,
\end{align*}
where the last inequality uses $\norm{\a_t}_{\matQ^{-1}}^2=\norm{\grad}^2+\inner{\grad}{\x_t}^2/D^2\le2\norm{\grad}^2$. The bound on $P_T$ is then obtained from $P_0=G^2$. In addition, the right-hand side of~\eqref{eq:betacheck} is bounded independently of the current trial, and hence~\eqref{eq:guard} holds after finitely many doublings. \hfill\jmlrBlackBox

\section{Conclusion}
\label{sec:conclusion}

In this paper, we investigate universal OCO with a single learner. We first propose a universal algorithm that attains $O(\frac{d}{\alpha}\log T)$ and $O(\frac{1}{\lambda}\log T)$ regret for exp-concave and strongly convex functions, respectively. We then improve the regret bound for general convex functions from $O(\sqrt{T\log T})$ to $O(\sqrt T)$ while retaining both logarithmic regret bounds. Finally, we extend the improved algorithm to the case where the gradient bound and the domain diameter are unknown. In the future, it would be interesting to investigate whether a single learner can also exploit the smoothness of functions, and whether the joint update can be solved with fewer projections.

\acks{%
Wenhao Yang, Peng Zhao, and Lijun Zhang are supported by NSFC~(62361146852).
The work of Matan Schliserman and Tomer Koren has received funding from the European Research Council (ERC) under the European Union's Horizon 2020 research and innovation program (grant agreement No.~101078075).
Views and opinions expressed are however those of the author(s) only and do not necessarily reflect those of the European Union or the European Research Council.
Neither the European Union nor the granting authority can be held responsible for them.
Their work received additional support from the Israel Science Foundation (ISF; grant numbers 2549/19 and 3174/23), from the Council for Higher Education in Israel under a Moonshot Project, and a fellowship from the Tel Aviv University Center for AI~and~Data~Science~(TAD).%
}

\bibliography{references}

@inproceedings{zinkevich2003,
  author = {Martin Zinkevich},
  title = {Online Convex Programming and Generalized Infinitesimal Gradient Ascent},
  booktitle = {Proceedings of the 20th International Conference on Machine Learning},
  pages = {928--936},
  year = {2003},
}

@inproceedings{cutkosky2020,
  author = {Ashok Cutkosky},
  title = {Parameter-free, Dynamic, and Strongly-Adaptive Online Learning},
  booktitle = {Proceedings of the 37th International Conference on Machine Learning},
  series = {Proceedings of Machine Learning Research},
  volume = {119},
  pages = {2250--2259},
  year = {2020},
}

@inproceedings{mhammedi2019,
  author = {Zakaria Mhammedi and Wouter M. Koolen and Tim van Erven},
  title = {{Lipschitz} Adaptivity with Multiple Learning Rates in Online Learning},
  booktitle = {Proceedings of the Thirty-Second Conference on Learning Theory},
  series = {Proceedings of Machine Learning Research},
  volume = {99},
  pages = {2490--2511},
  year = {2019},
}

@article{hazan2007,
  author = {Elad Hazan and Amit Agarwal and Satyen Kale},
  title = {Logarithmic Regret Algorithms for Online Convex Optimization},
  journal = {Machine Learning},
  volume = {69},
  number = {2--3},
  pages = {169--192},
  year = {2007},
}

@inproceedings{vanerven2016,
  author = {Tim van Erven and Wouter M. Koolen},
  title = {{MetaGrad}: Multiple Learning Rates in Online Learning},
  booktitle = {Advances in Neural Information Processing Systems},
  volume = {29},
  pages = {3666--3674},
  year = {2016},
}

@article{vanerven2021,
  author = {Tim van Erven and Wouter M. Koolen and Dirk van der Hoeven},
  title = {{MetaGrad}: Adaptation Using Multiple Learning Rates in Online Learning},
  journal = {Journal of Machine Learning Research},
  volume = {22},
  number = {161},
  pages = {1--61},
  year = {2021},
}

@inproceedings{wang2020maler,
  author = {Guanghui Wang and Shiyin Lu and Lijun Zhang},
  title = {Adaptivity and Optimality: A Universal Algorithm for Online Convex Optimization},
  booktitle = {Proceedings of the 35th Uncertainty in Artificial Intelligence Conference},
  series = {Proceedings of Machine Learning Research},
  volume = {115},
  pages = {659--668},
  year = {2020},
}

@inproceedings{zhang2022usc,
  author = {Lijun Zhang and Guanghui Wang and Jinfeng Yi and Tianbao Yang},
  title = {A Simple Yet Universal Strategy for Online Convex Optimization},
  booktitle = {Proceedings of the 39th International Conference on Machine Learning},
  series = {Proceedings of Machine Learning Research},
  volume = {162},
  pages = {26605--26623},
  year = {2022},
}

@inproceedings{wang2020smallloss,
  author = {Guanghui Wang and Shiyin Lu and Yao Hu and Lijun Zhang},
  title = {Adapting to Smoothness: A More Universal Algorithm for Online Convex Optimization},
  booktitle = {Proceedings of the AAAI Conference on Artificial Intelligence},
  volume = {34},
  pages = {6162--6169},
  year = {2020},
}

@inproceedings{gaillard2014,
  author = {Pierre Gaillard and Gilles Stoltz and Tim van Erven},
  title = {A Second-Order Bound with Excess Losses},
  booktitle = {Proceedings of the 27th Conference on Learning Theory},
  series = {Proceedings of Machine Learning Research},
  volume = {35},
  pages = {176--196},
  year = {2014},
}

@inproceedings{cutkosky2018,
  author = {Ashok Cutkosky and Francesco Orabona},
  title = {Black-Box Reductions for Parameter-Free Online Learning in {Banach} Spaces},
  booktitle = {Proceedings of the 31st Conference on Learning Theory},
  series = {Proceedings of Machine Learning Research},
  volume = {75},
  pages = {1493--1529},
  year = {2018},
}

@inproceedings{grandclement2021,
  author = {Julien Grand-Cl{\'e}ment and Christian Kroer},
  title = {Conic {Blackwell} Algorithm: Parameter-Free Convex-Concave Saddle-Point Solving},
  booktitle = {Advances in Neural Information Processing Systems},
  volume = {34},
  pages = {9587--9599},
  year = {2021},
}

@book{boyd2004,
  author = {Stephen Boyd and Lieven Vandenberghe},
  title = {Convex Optimization},
  publisher = {Cambridge University Press},
  year = {2004},
}

@inproceedings{yang2024projection,
  author = {Wenhao Yang and Yibo Wang and Peng Zhao and Lijun Zhang},
  title = {Universal Online Convex Optimization with {1} Projection per Round},
  booktitle = {Advances in Neural Information Processing Systems},
  volume = {37},
  pages = {31438--31472},
  year = {2024},
}

@article{zhang2025second,
  author = {Lijun Zhang and Yibo Wang and Guanghui Wang and Jinfeng Yi and Tianbao Yang},
  title = {Universal Online Convex Optimization Meets Second-order Bounds},
  journal = {Journal of Machine Learning Research},
  volume = {26},
  number = {152},
  pages = {1--53},
  year = {2025},
}

@misc{grandclement2026,
  author = {Julien Grand-Cl{\'e}ment and Joon Kwon and Francesco Orabona},
  title = {Conic-Lifting for Learning-rate-free Convex Optimization},
  howpublished = {arXiv preprint arXiv:2610.39531},
  year = {2026},
}

@misc{asgari2026,
  author = {Kamiar Asgari},
  title = {Gradient-Only Online Convex Optimization with a Single Quadratic Leader},
  howpublished = {arXiv preprint arXiv:2610.00190},
  year = {2026},
}

@article{anderson1969,
  author = {Anderson, Jr., W. N. and R. J. Duffin},
  title = {Series and Parallel Addition of Matrices},
  journal = {Journal of Mathematical Analysis and Applications},
  volume = {26},
  number = {3},
  pages = {576--594},
  year = {1969},
}

@article{shalevshwartz2012,
  author = {Shai Shalev-Shwartz},
  title = {Online Learning and Online Convex Optimization},
  journal = {Foundations and Trends in Machine Learning},
  volume = {4},
  number = {2},
  pages = {107--194},
  year = {2012},
}

@article{hazan2016,
  author = {Elad Hazan},
  title = {Introduction to Online Convex Optimization},
  journal = {Foundations and Trends in Optimization},
  volume = {2},
  number = {3--4},
  pages = {157--325},
  year = {2016},
}

@inproceedings{abernethy2008,
  author = {Jacob Abernethy and Peter L. Bartlett and Alexander Rakhlin and Ambuj Tewari},
  title = {Optimal Strategies and Minimax Lower Bounds for Online Convex Games},
  booktitle = {Proceedings of the 21st Annual Conference on Learning Theory},
  pages = {415--424},
  year = {2008},
}

@article{ordentlich1998,
  author = {Erik Ordentlich and Thomas M. Cover},
  title = {The Cost of Achieving the Best Portfolio in Hindsight},
  journal = {Mathematics of Operations Research},
  volume = {23},
  number = {4},
  pages = {960--982},
  year = {1998},
}

@inproceedings{bartlett2007,
  author = {Peter L. Bartlett and Elad Hazan and Alexander Rakhlin},
  title = {Adaptive Online Gradient Descent},
  booktitle = {Advances in Neural Information Processing Systems},
  volume = {20},
  pages = {65--72},
  year = {2007},
}

@inproceedings{zhang2021dual,
  author = {Lijun Zhang and Guanghui Wang and Wei-Wei Tu and Wei Jiang and Zhi-Hua Zhou},
  title = {Dual Adaptivity: A Universal Algorithm for Minimizing the Adaptive Regret of Convex Functions},
  booktitle = {Advances in Neural Information Processing Systems},
  volume = {34},
  year = {2021},
}

@inproceedings{yan2023,
  author = {Yu-Hu Yan and Peng Zhao and Zhi-Hua Zhou},
  title = {Universal Online Learning with Gradient Variations: A Multi-layer Online Ensemble Approach},
  booktitle = {Advances in Neural Information Processing Systems},
  volume = {36},
  pages = {37682--37715},
  year = {2023},
}

@inproceedings{yan2024,
  author = {Yu-Hu Yan and Peng Zhao and Zhi-Hua Zhou},
  title = {A Simple and Optimal Approach for Universal Online Learning with Gradient Variations},
  booktitle = {Advances in Neural Information Processing Systems},
  volume = {37},
  pages = {11132--11163},
  year = {2024},
}

@misc{zhao2025,
  author = {Peng Zhao and Yu-Hu Yan and Hang Yu and Zhi-Hua Zhou},
  title = {Adaptivity and Universality: Problem-dependent Universal Regret for Online Convex Optimization},
  howpublished = {arXiv preprint arXiv:2511.19937},
  year = {2025},
}

@misc{qiu2026,
  author = {Hao Qiu and Andrew Jacobsen and Emmanuel Esposito and Mengxiao Zhang},
  title = {Universal Online Convex Optimization With Delayed Feedback},
  howpublished = {arXiv preprint arXiv:2610.28058},
  year = {2026},
}

@inproceedings{mcmahan2014,
  author = {H. Brendan McMahan and Francesco Orabona},
  title = {Unconstrained Online Linear Learning in {Hilbert} Spaces: Minimax Algorithms and Normal Approximations},
  booktitle = {Proceedings of the 27th Conference on Learning Theory},
  series = {Proceedings of Machine Learning Research},
  volume = {35},
  pages = {1020--1039},
  year = {2014},
}

@inproceedings{orabona2016,
  author = {Francesco Orabona and D{\'a}vid P{\'a}l},
  title = {Coin Betting and Parameter-Free Online Learning},
  booktitle = {Advances in Neural Information Processing Systems},
  volume = {29},
  pages = {577--585},
  year = {2016},
}

@article{orabona2018,
  author = {Francesco Orabona and D{\'a}vid P{\'a}l},
  title = {Scale-Free Online Learning},
  journal = {Theoretical Computer Science},
  volume = {716},
  pages = {50--69},
  year = {2018},
}

@inproceedings{cutkosky2017,
  author = {Ashok Cutkosky and Kwabena Boahen},
  title = {Online Learning Without Prior Information},
  booktitle = {Proceedings of the 2017 Conference on Learning Theory},
  series = {Proceedings of Machine Learning Research},
  volume = {65},
  pages = {643--677},
  year = {2017},
}

@inproceedings{cutkosky2019,
  author = {Ashok Cutkosky},
  title = {Artificial Constraints and Hints for Unbounded Online Learning},
  booktitle = {Proceedings of the Thirty-Second Conference on Learning Theory},
  series = {Proceedings of Machine Learning Research},
  volume = {99},
  pages = {874--894},
  year = {2019},
}

@inproceedings{mhammedi2020,
  author = {Zakaria Mhammedi and Wouter M. Koolen},
  title = {{Lipschitz} and Comparator-Norm Adaptivity in Online Learning},
  booktitle = {Proceedings of the Thirty-Third Conference on Learning Theory},
  series = {Proceedings of Machine Learning Research},
  volume = {125},
  pages = {2858--2887},
  year = {2020},
}

@inproceedings{cutkosky2024,
  author = {Ashok Cutkosky and Zakaria Mhammedi},
  title = {Fully Unconstrained Online Learning},
  booktitle = {Advances in Neural Information Processing Systems},
  volume = {37},
  year = {2024},
}

@inproceedings{abernethy2011,
  author = {Jacob Abernethy and Peter L. Bartlett and Elad Hazan},
  title = {{Blackwell} Approachability and No-Regret Learning are Equivalent},
  booktitle = {Proceedings of the 24th Annual Conference on Learning Theory},
  series = {Proceedings of Machine Learning Research},
  volume = {19},
  pages = {27--46},
  year = {2011},
}

@article{duchi2011,
  author = {John Duchi and Elad Hazan and Yoram Singer},
  title = {Adaptive Subgradient Methods for Online Learning and Stochastic Optimization},
  journal = {Journal of Machine Learning Research},
  volume = {12},
  number = {61},
  pages = {2121--2159},
  year = {2011},
}

@article{mcmahan2017,
  author = {H. Brendan McMahan},
  title = {A Survey of Algorithms and Analysis for Adaptive Online Learning},
  journal = {Journal of Machine Learning Research},
  volume = {18},
  number = {90},
  pages = {1--50},
  year = {2017},
}

@book{bianchi-2006-prediction,
  title = {Prediction, Learning, and Games},
  publisher = {Cambridge University Press},
  year = {2006},
  author = {Cesa-Bianchi, Nicol\`{o} and Lugosi, G{\'a}bor},
}

@article{JMLR24:Sword++,
    author = {Peng Zhao and
                    Yu-Jie Zhang and
                    Lijun Zhang and
                    Zhi-Hua Zhou},
    title = {Adaptivity and Non-stationarity: Problem-dependent Dynamic Regret for Online Convex Optimization},
    journal = {Journal of Machine Learning Research},
    volume = {25},
    number = {98},
    pages = {1--52},
    year = {2024}
}

\clearpage
\appendix

\section{Omitted proofs and details}
\label{app:lift}

\subsection{Proof of Lemma~\ref{lem:parallel} and the stability bound}
\label{app:metric}

{\renewcommand{\proofname}{Proof of Lemma~\ref{lem:parallel}}
\begin{proof}
We use~\eqref{eq:matrices} with $\beta_t\matW$ in place of $\matW$, where $\beta_t=1$ for Algorithm~\ref{alg:quad}. The strictly convex quadratic minimization over $\p+\q=\w$ has the first-order condition $k\matA_t\p=\matS_t\q$, whose solution is
\begin{equation*}
 \p=\frac{1}{k}\matA_t^{-1}\matH_t\w,\qquad
 \q=\matS_t^{-1}\matH_t\w.
\end{equation*}
Substitution proves the variational identity, and the feasible splits $(\w,\zero)$ and $(\zero,\w)$ yield the two upper bounds. As the data matrices are positive semidefinite, the objective is at least
\begin{equation*}
 \beta_t(k\norm{\p}_{\matW}^2+\norm{\q}_{\matW}^2)
 \ge\frac{k\beta_t}{k+1}\norm{\w}_{\matW}^2,
\end{equation*}
which proves $\matH_t\succeq\beta_t\matW/2$. For each split, the difference between the new and old objectives is at least
\begin{align*}
 k(\a_t^\top\p)^2+\norm{\grad}^2\norm{\matB_t\q}^2
 &\ge k(\a_t^\top\p)^2+(\a_t^\top\q)^2\\
 &\ge\frac{k}{k+1}(\a_t^\top\w)^2.
\end{align*}
Minimization over the splits proves the increment bound. The same proof holds for a changing regularizer whenever $\beta_t\matW_t\succeq\beta_{t-1}\matW_{t-1}$.
\end{proof}}

For the following lemma, fix an interval $I=\{\tau+1,\ldots,b\}$ of $n$ rounds. Let $m,r>0$ and $\matW_*=\diag(m^2\matI_d,m^2r^2)$, and consider vectors $\h_t\in\R^d$. We take $\h_t=\grad$ for Algorithms~\ref{alg:quad} and~\ref{alg:single}, and $\h_t=\gamma_t\grad$ for Algorithm~\ref{alg:free}. Define
\begin{align*}
 \overline{\matA}_t&=\matW_*+
       \sum_{i=\tau+1}^t\matB_i^\top\h_i\h_i^\top\matB_i,\\
 \overline{\matS}_t&=\matW_*+
       \sum_{i=\tau+1}^t\norm{\h_i}^2\matB_i^\top\matB_i .
\end{align*}

\begin{lemma}\label{lem:stability}
Suppose $\norm{\h_t}\le m Q$ and $\norm{\h_t}\norm{\x_t}\le mrQ$ for $t\in I$, and that $\overline{\matA}_t\preceq3\matA_{t-1}$ and $\overline{\matS}_t\preceq3\matS_{t-1}$. Then
\begin{equation*}
 \sum_{t\in I}\norm{\matB_t^\top\h_t}_{\matH_{t-1}^{-1}}^2
 \le3\left(\log(1+2nQ^2/k)+2\log(1+nQ^2)\right)
 \le9\log(1+nQ^2).
\end{equation*}
\end{lemma}

\begin{proof}
The matrix comparisons and~\eqref{eq:parallel} imply
\begin{equation*}
 \norm{\matB_t^\top\h_t}_{\matH_{t-1}^{-1}}^2
 \le\frac3k\norm{\matB_t^\top\h_t}_{\overline{\matA}_t^{-1}}^2
      +3\norm{\matB_t^\top\h_t}_{\overline{\matS}_t^{-1}}^2 .
\end{equation*}
For the first term, let $v_t=\norm{\matB_t^\top\h_t}_{\overline{\matA}_{t-1}^{-1}}^2$. The rank-one inverse formula and the matrix determinant lemma imply
\begin{equation*}
 \norm{\matB_t^\top\h_t}_{\overline{\matA}_t^{-1}}^2
 =\frac{v_t}{1+v_t}\le\log(1+v_t)
 =\log\frac{\det\overline{\matA}_t}{\det\overline{\matA}_{t-1}}.
\end{equation*}
Since $\norm{\matB_t^\top\h_t}_{\matW_*^{-1}}^2\le2Q^2$, the trace of $\matW_*^{-1/2}\overline{\matA}_b\matW_*^{-1/2}$ is at most $k+2nQ^2$. The arithmetic--geometric mean inequality applied to its eigenvalues yields
\begin{equation*}
 \frac1k\sum_{t\in I}\norm{\matB_t^\top\h_t}_{\overline{\matA}_t^{-1}}^2
 \le\frac1k\log\frac{\det\overline{\matA}_b}{\det\matW_*}
 \le\log(1+2nQ^2/k).
\end{equation*}
For $\overline{\matS}_t$, a determinant bound would incur a factor of $d$, and we instead use the scalar Schur complement \citep[Section~6.3]{asgari2026}. With $n_t\matI_d$ as the upper-left block, define
\begin{align*}
 n_t&=m^2+\sum_{i=\tau+1}^t\norm{\h_i}^2,\qquad
 \muvec_t=\frac{1}{n_t}\sum_{i=\tau+1}^t\norm{\h_i}^2\x_i,\\
 s_t&=m^2r^2+\sum_{i=\tau+1}^t\norm{\h_i}^2\norm{\x_i}^2-n_t\norm{\muvec_t}^2 .
\end{align*}
By completing the square, we have $\norm{(\v,\eta)}_{\overline{\matS}_t}^2=n_t\norm{\v-\eta\muvec_t}^2+s_t\eta^2$, and in the corresponding dual coordinates,
\begin{equation*}
 \norm{\matB_t^\top\h_t}_{\overline{\matS}_t^{-1}}^2
   =\frac{\norm{\h_t}^2}{n_t}
       +\frac{\inner{\h_t}{\x_t-\muvec_t}^2}{s_t}.
\end{equation*}
The identities
\begin{equation*}
 \x_t-\muvec_t=\frac{n_{t-1}}{n_t}(\x_t-\muvec_{t-1}),\qquad
 s_t-s_{t-1}=\frac{n_{t-1}}{n_t}\norm{\h_t}^2\norm{\x_t-\muvec_{t-1}}^2
\end{equation*}
imply $\inner{\h_t}{\x_t-\muvec_t}^2\le s_t-s_{t-1}$. Therefore
\begin{align*}
 \sum_{t\in I}\norm{\matB_t^\top\h_t}_{\overline{\matS}_t^{-1}}^2
 &\le\sum_{t\in I}\left(\frac{n_t-n_{t-1}}{n_t}
                          +\frac{s_t-s_{t-1}}{s_t}\right)\\
 &\le\log\frac{n_b}{m^2}+\log\frac{s_b}{m^2r^2}
 \le2\log(1+nQ^2),
\end{align*}
where the last step uses the two assumptions on $\h_t$ and $\x_t$. Together with $k\ge2$, these estimates prove the lemma.
\end{proof}

For Algorithms~\ref{alg:quad} and~\ref{alg:single}, we take $\tau=0$, $b=T$, $m=G$, $r=D$, $\h_t=\grad$, and $Q=1$. For any $\w=(\v,\eta)$, we have
\begin{equation*}
 (\a_t^\top\w)^2\le\norm{\grad}^2\norm{\v-\eta\x_t}^2
 \le2G^2(\norm{\v}^2+D^2\eta^2)=2\norm{\w}_{\matW}^2.
\end{equation*}
Since each auxiliary matrix before round $t$ is dominated by its actual counterpart, this increment bound proves both comparisons in Lemma~\ref{lem:stability}. Consequently, $\Lambda_T\le9\log(1+T)$ holds for any nondecreasing multipliers starting at one.

\subsection{Proof of Lemma~\ref{lem:quadregret}}
\label{app:quadratic}

The argument holds for any nondecreasing positive definite metrics $\matH_t$ in~\eqref{eq:quadratic}. Define
\begin{equation*}
 J_t(\z)=\sum_{i=1}^t\inner{\a_i}{\z}+\frac12\norm{\z}_{\matH_t}^2,
 \qquad j_t=\min_{\z\in\C_\infty}J_t(\z).
\end{equation*}
Since $\z_t$ minimizes $J_{t-1}$ over the cone, optimality yields
$J_{t-1}(\z)-j_{t-1}\ge\norm{\z-\z_t}_{\matH_{t-1}}^2/2$. For every $\z\in\C_\infty$, it follows from $\inner{\a_t}{\z_t}=0$ that
\begin{align*}
 J_t(\z)-j_{t-1}
 &\ge\frac12\norm{\z-\z_t}_{\matH_{t-1}}^2+\inner{\a_t}{\z-\z_t}\\
 &\ge-\frac12\norm{\a_t}_{\matH_{t-1}^{-1}}^2.
\end{align*}
We minimize the left-hand side over $\z$ and sum from $j_0=0$ to obtain $j_T\ge-\Lambda_T/2$. The substitution of the comparison point $(\eta\x,\eta)$ into $J_T$ then yields
\begin{equation*}
 \sum_{t=1}^T\lin\le\frac{\Lambda_T}{2\eta}+\frac{\eta}{2}\norm{(\x,1)}_{\matH_T}^2,
\end{equation*}
and Lemma~\ref{lem:quadregret} follows from $\Lambda_T\le9\log(1+T)$ in Appendix~\ref{app:metric}.

\subsection{Proof of~\texorpdfstring{\eqref{eq:polar} and~\eqref{eq:leader}}{(\ref{eq:polar}) and (\ref{eq:leader})}}
\label{app:duality}

We consider the general form used in both algorithms, where the matrices $\matQ_t,\matH_t$ are positive definite and the reference scale $m$ is positive. For Algorithm~\ref{alg:single}, we have $\matQ_t=\matQ$ and $m=G$. Let
\begin{equation*}
 \matL_t(c)=\matQ_t^{-1}+c\matH_t^{-1},\qquad
 F_t(\xivec)=\frac12\norm{\xivec}_{\matH_t^{-1}}^2,
\end{equation*}
\begin{equation*}
 \Psi_t(\xivec)=\frac12\norm{\xivec}_{\matQ_t^{-1}}^2+
 m^2\exp\left(\frac{F_t(\xivec)-3\Lambda_t}{8}\right).
\end{equation*}
Let $E_t$ denote the second term of $\Psi_t$.

The minimum of $\Psi_t(\tht_t-\nuvec)$ over $\nuvec\in\C_\infty^\circ$ exists and is unique by coercivity and strong convexity. Denote the minimizer by $\nuvec_t$, and define
\begin{equation*}
 \xivec_t=\tht_t-\nuvec_t,\qquad
 c_{t+1}=\frac{E_t(\xivec_t)}{8},\qquad
 \z_{t+1}=\nabla\Psi_t(\xivec_t)=\matL_t(c_{t+1})\xivec_t.
\end{equation*}
The first-order optimality condition implies
$\inner{\z_{t+1}}{\nuvec-\nuvec_t}\le0$ for all $\nuvec\in\C_\infty^\circ$. The choices $\nuvec=\zero$ and $\nuvec=2\nuvec_t$ yield $\inner{\z_{t+1}}{\nuvec_t}=0$, and hence $\inner{\z_{t+1}}{\nuvec}\le0$ for every $\nuvec\in\C_\infty^\circ$. By the bipolar theorem for closed convex cones, we obtain $\z_{t+1}\in\C_\infty$.

For any feasible $\z$, we now have
\begin{equation*}
 \inner{\matL_t(c_{t+1})^{-1}\z_{t+1}-\tht_t}{\z-\z_{t+1}}
 =-\inner{\nuvec_t}{\z-\z_{t+1}}\ge0.
\end{equation*}
The above inequality is the first-order condition in $\z$ for~\eqref{eq:joint}. For the scalar, we have
\begin{equation*}
 \frac{d}{dc}\matL_t(c)^{-1}=-\matL_t(c)^{-1}\matH_t^{-1}\matL_t(c)^{-1},
\end{equation*}
and the derivative of the objective in $c$ at the candidate is thus
\begin{equation*}
 -F_t(\xivec_t)+8\log(8c_{t+1}/m^2)+3\Lambda_t=0.
\end{equation*}
It remains to prove that~\eqref{eq:joint} is jointly convex. Its quadratic term satisfies
\begin{equation*}
 \frac12\norm{\z}_{\matL_t(c)^{-1}}^2
 =\max_{\xivec\in\R^k}\left\{\inner{\z}{\xivec}
     -\frac12\norm{\xivec}_{\matQ_t^{-1}}^2
     -\frac{c}{2}\norm{\xivec}_{\matH_t^{-1}}^2\right\},
\end{equation*}
which is a maximum of affine functions of $(\z,c)$. Since the entropy term is strictly convex in $c$, the objective is jointly convex, and the candidate is optimal. Two minimizers must have the same scalar by strict convexity of the entropy term, and then the same lifted decision by positive definiteness of the quadratic term, which proves the uniqueness.

\subsection{Computation of the joint update}
\label{app:solver}

For fixed $c\ge0$, define
\begin{align*}
 \nuvec(c)&=\argmin_{\nuvec\in\C_\infty^\circ}
             \norm{\tht_t-\nuvec}_{\matL_t(c)}^2,\qquad
 \xivec(c)=\tht_t-\nuvec(c),\\
 \z(c)&=\matL_t(c)\xivec(c)
 =\argmin_{\z\in\C_\infty}\norm{\z-\matL_t(c)\tht_t}_{\matL_t(c)^{-1}}^2 .
\end{align*}
The last equality follows from the cone optimality conditions proved above. A metric projection onto $\C_\infty$ therefore provides $\z(c)$ and hence $\xivec(c)$. The desired scalar solves
\begin{equation}
 8c=E_t(\xivec(c)).
 \label{eq:root}
\end{equation}
For $c_1<c_2$, the sum of the two optimality inequalities defining $\nuvec(c_1)$ and $\nuvec(c_2)$ yields
\begin{equation*}
 (c_2-c_1)\big(F_t(\xivec(c_2))-F_t(\xivec(c_1))\big)\le0 .
\end{equation*}
By uniqueness and uniform coercivity on compact intervals, $\xivec(c)$ is continuous in $c$. Hence, the right-hand side of~\eqref{eq:root} is continuous and nonincreasing, and the left-hand side is strictly increasing. The unique root $c_*$ thus satisfies
\begin{equation*}
 \frac{m^2}{8}\exp\left(-\frac{3\Lambda_t}{8}\right)\le c_*\le\frac{E_t(\xivec(0))}{8},
\end{equation*}
and can be computed by bisection, where each step requires one metric projection onto $\C_\infty$. By the previous subsection, the solution of~\eqref{eq:joint} is $(\z(c_*),c_*)$.

\section{Proof of Theorem~\ref{thm:free}}
\label{app:free}

In the following, we first bound the cost of rescaling and restarting, and then analyze each phase between two consecutive restarts. Let $B=DM_T$. If $B=0$, either the domain is a singleton or every observed gradient is zero, and convexity implies $\Reg_T(\x)\le0$. We therefore assume $B>0$ in the following.

\subsection{Decomposition over phases}
\label{app:discard}

\begin{lemma}\label{lem:certificate}
For every $t\ge1$ and $\x\in\X$, Algorithm~\ref{alg:free} satisfies
\begin{equation*}
 \lin\le 2K_t+\frac{DM_t}{t^2}.
\end{equation*}
Moreover, if $K_t=0$, then $\lin\le0$.
\end{lemma}
\begin{proof}
The case $\grad=\zero$ is trivial. Otherwise, by the optimality of the projection and $\norm{\p_t}\le\rho$,
\begin{equation*}
 \inner{\grad}{\p_t-\x}
 \le\frac{M_t}{t^2\rho}\inner{\p_t}{\x-\p_t}
 \le\frac{DM_t}{t^2}.
\end{equation*}
The first claim follows from $\inner{\grad}{\x_t-\p_t}\le2M_tR_t$. If $K_t=0$, then $\x_t=\p_t=\zero$, and the first inequality in the above display implies $\lin\le0$.
\end{proof}

By Lemma~\ref{lem:certificate}, for every ordinary round $t$, the cost of rescaling satisfies
\begin{equation}
 (1-\gamma_t)\lin
 \le 2(K_t-K_{t-1})+\frac{DM_t}{t^2}.
 \label{eq:clipping}
\end{equation}

If there is no restart round, then $K_t=0$ for all $t$, and every linearized regret is nonpositive by Lemma~\ref{lem:certificate}. If there is a single restart round $q$, the linearized regret before round $q$ is nonpositive, and we consider the interval $(q,T]$. Otherwise, let $p<q$ be the last two restart rounds, and consider the intervals $(p,q-1]$ and $(q,T]$. The restarting rule implies $pK_p<qK_p<K_q\le B$. Since $K_t$ is nondecreasing, it follows from Lemma~\ref{lem:certificate} that
\begin{equation*}
 \sum_{t=1}^p\lin\le 2pK_p+B\sum_{t=1}^p\frac1{t^2}\le 2B+B\sum_{t=1}^p\frac1{t^2}.
\end{equation*}
The linearized regret in round $q$ is at most $B$. Let $\mathcal I$ denote the collection of the above intervals that are nonempty. By~\eqref{eq:clipping}, the total cost of rescaling over these intervals is at most $2B$ plus the sum of $B/t^2$ over their rounds. Since $\sum_{t\ge1}t^{-2}=\pi^2/6<2$, we obtain
\begin{equation}
 \sum_{t=1}^T\lin
 \le 7B+\sum_{I\in\mathcal I}\sum_{t\in I}\gamma_t\lin .
 \label{eq:discard}
\end{equation}

\subsection{Stability and potential within a phase}
\label{app:phase}

Consider an interval $I=(\tau,b]$ that immediately follows a restart round $\tau$ and contains only ordinary rounds. Let $n=b-\tau$, $m=M_\tau$, $r=R_\tau$, and $Q=K_b/K_\tau$. Since $M_t$ and $R_t$ are nondecreasing, the restarting rule ensures
\begin{equation}
 \frac{M_b}{m}\le Q,\qquad \frac{R_b}{r}\le Q,\qquad Q\le b\le T.
 \label{eq:recordsratio}
\end{equation}

\paragraph{Stability.}
Since $\norm{\grad}\le M_t$, $\norm{\x_t}\le R_t$, and $\gamma_tR_t/R_{t-1}=M_{t-1}/M_t\le1$ for every $t\in I$, we have
\begin{align}
 \gamma_t\norm{\grad}&\le M_{t-1},&
 \gamma_t\norm{\grad}\norm{\x_t}&\le K_{t-1},\notag\\
 \norm{\gamma_t\a_t}_{\matW_{t-1}^{-1}}^2&\le2,&
 \norm{\gamma_t\a_t}_{\matQ_{t-1}^{-1}}^2&\le2\norm{\grad}^2 .
 \label{eq:scalednorm}
\end{align}
In Lemma~\ref{lem:stability}, we take $\h_t=\gamma_t\grad$, $\matW_*=\matW_\tau$, and $Q$ from~\eqref{eq:recordsratio}. Then, $\norm{\h_t}\le M_b\le mQ$ and $\norm{\h_t}\norm{\x_t}\le K_b=mrQ$. Since $\matA_{t-1}$ and $\matS_{t-1}$ contain all the original gradients and their regularizer dominates $\matW_\tau$, we have $\overline{\matA}_{t-1}\preceq\matA_{t-1}$ and $\overline{\matS}_{t-1}\preceq\matS_{t-1}$. Furthermore, for any $\w=(\v,\eta)$, \eqref{eq:scalednorm} implies
\begin{equation*}
 \big(\h_t^\top\matB_t\w\big)^2
 \le\norm{\h_t}^2\norm{\v-\eta\x_t}^2
 \le2M_{t-1}^2\norm{\v}^2+2K_{t-1}^2\eta^2
 =2\norm{\w}_{\matW_{t-1}}^2 .
\end{equation*}
Therefore, $\overline{\matA}_t\preceq3\matA_{t-1}$ and $\overline{\matS}_t\preceq3\matS_{t-1}$. By Lemma~\ref{lem:stability} and $\Lambda_\tau=0$,
\begin{equation}
 \Lambda_b\le9\log(1+nQ^2).
 \label{eq:freelambda}
\end{equation}

\paragraph{Potential.}
We use~\eqref{eq:potential}--\eqref{eq:leader} with $\matQ_t$ and $m$ in place of $\matQ$ and $G$. Since $\tht_\tau=\zero$ and $\Lambda_\tau=0$, we have $\xivec_\tau=\zero$ and $P_\tau=m^2$. For each round $t\in I$, we replace $\a_t$ in the proof of Lemma~\ref{lem:onestep} by $\gamma_t\a_t$. The increment condition remains valid since $\matH_t-\matH_{t-1}\succeq\a_t\a_t^\top/2\succeq\gamma_t^2\a_t\a_t^\top/2$, and $|s|\le\sqrt2$ is ensured by~\eqref{eq:scalednorm} and the norm condition. By $\matQ_t^{-1}\preceq\matQ_{t-1}^{-1}$,
\begin{equation*}
 P_t\le P_{t-1}-\gamma_t\inner{\a_t}{\z_t}
                +\frac12\norm{\gamma_t\a_t}_{\matQ_{t-1}^{-1}}^2
 \le P_{t-1}+\norm{\grad}^2 .
\end{equation*}
Therefore, for each trial of the multiplier,
\begin{equation}
 P_b\le m^2+\sum_{t\in I}\norm{\grad}^2,\qquad
 \frac{P_b}{m^2}\le1+nQ^2.
 \label{eq:freeP}
\end{equation}
By~\eqref{eq:betacheck}, \eqref{eq:freelambda}, and~\eqref{eq:freeP}, we have
\begin{equation}
 F_b(\xivec_b)\le35\log(1+nQ^2)\le L_T,\qquad
 L_T=35\log(1+T^3).
 \label{eq:freeF}
\end{equation}
This bound holds for every trial in every ordinary round. By~\eqref{eq:betacheck}, the norm condition fails only if the current multiplier is less than $4L_T$. Since the multiplier is unchanged in restart rounds, we have $\beta_T\le8L_T$.

\subsection{Regret bounds for the three function types}
\label{app:transfer}

For each interval $I=(\tau,b]\in\mathcal I$, the linear term is reset at round $\tau$. By~\eqref{eq:identity} and $\nuvec_b\in\C_\infty^\circ$,
\begin{equation}
 \sum_{t\in I}\gamma_t\lin
 =\inner{\tht_b}{(\x,1)}
 \le\inner{\xivec_b}{(\x,1)} .
 \label{eq:phasecompare}
\end{equation}

\paragraph{General convex functions.}
By the Euclidean term in the potential and $R_b\le D$,
\begin{equation*}
 \inner{\xivec_b}{(\x,1)}
 \le\sqrt{2P_b}\sqrt{\norm{\x}^2+R_b^2}
 \le2D\sqrt{P_b}.
\end{equation*}
Let $\tau_0$ be the starting round of the first interval in $\mathcal I$. The term $M_{\tau_0}^2$ in~\eqref{eq:freeP} is at most the sum of the squared gradient norms through round $\tau_0$, and the corresponding term of the second interval is at most $M_T^2$. Hence, the sum of $P_b$ over $\mathcal I$ is at most $\gradenergy+M_T^2\le2\gradenergy$. By~\eqref{eq:discard}, \eqref{eq:phasecompare}, and the Cauchy--Schwarz inequality,
\begin{equation*}
 \Reg_T(\x)\le7B+2D\sum_{(\tau,b]\in\mathcal I}\sqrt{P_b}
 \le11D\sqrt{\gradenergy}.
\end{equation*}

\paragraph{A common second-order bound.}
For any $\eta>0$, we evaluate the quadratic representation of $F_b$ at $(\eta/2)(\x,1)$. By~\eqref{eq:freeF} and~\eqref{eq:phasecompare},
\begin{equation*}
 \sum_{t\in I}\gamma_t\lin
 \le\frac{2L_T}{\eta}+\frac{\eta}{4}\norm{(\x,1)}_{\matH_b}^2 .
\end{equation*}
Since $\norm{(\x,1)}_{\matW_b}^2\le2B^2$, $\beta_b\le\beta_T$, and $\mathcal I$ contains at most two intervals, Lemma~\ref{lem:parallel} and~\eqref{eq:discard} imply
\begin{equation}
 \sum_{t=1}^T\lin
 \le7B+\frac{4L_T}{\eta}
 +\frac{\eta}{2}\min\left\{
 \begin{aligned}
 & k\left(2\beta_T B^2+\sqdir\right),\\
 & 2\beta_T B^2+\sqdist
 \end{aligned}\right\}.
 \label{eq:freecomparison}
\end{equation}

\paragraph{Exp-concave functions.}
Let $\sigma=\min\{\alpha,1/(4B)\}$. We first verify~\eqref{eq:expineq} for this choice of $\sigma$. Since $\exp(-\sigma f_t)$ is concave, its tangent at $\x_t$ implies
\begin{equation*}
 \exp\big(\sigma(f_t(\x_t)-f_t(\x))\big)\le1+\sigma\lin .
\end{equation*}
Then, \eqref{eq:expineq} follows from $|\sigma\lin|\le1/4$ and $\log(1+u)\le u-u^2/4$ for $|u|\le1/4$. With $\eta=\sigma/(2k)$, the first bound in~\eqref{eq:freecomparison} yields
\begin{align*}
 \Reg_T(\x)
 &\le 7B+\frac{4L_T}{\eta}+k\eta\beta_T B^2
       +\left(\frac{k\eta}{2}-\frac{\sigma}{4}\right)\sqdir\\
 &\le 7B+8k L_T\max\{4B,1/\alpha\}+\frac{\beta_T B}{8}.
\end{align*}
The desired bound is obtained from $\beta_T\le8L_T$, $k\le2d$, and $L_T\le140\log T$.

\paragraph{Strongly convex functions.}
Let $\eta=\min\{1/B,\lambda/M_T^2\}$. By Definition~\ref{def:sc} and the second bound in~\eqref{eq:freecomparison},
\begin{align*}
 \Reg_T(\x)
 &\le7B+\frac{4L_T}{\eta}+\eta\beta_T B^2
     +\frac12\sum_{t=1}^T\left(\eta\norm{\grad}^2-\lambda\right)\norm{\x_t-\x}^2\\
 &\le7B+4L_T\max\{B,M_T^2/\lambda\}+\beta_T B,
\end{align*}
where the last step uses $\eta\norm{\grad}^2\le\lambda$. Together with $\beta_T\le8L_T$ and $L_T\le140\log T$, this completes the proof of Theorem~\ref{thm:free}. \hfill\jmlrBlackBox

\end{document}